%% file: hicss.tex
\documentclass[10pt]{article}
\input{hicss-packages.tex}

\title{Thinking Slow about Ethics: Theory of Mind and the Limits of Neural Moral Reasoning}

\author{
Jessica Ciupa \\
Informatics Forum \\
University of Edinburgh \\
{\underline{j.e.ciupa@sms.ed.ac.uk}}
\And
Nijesh Upreti \\
Informatics Forum \\
University of Edinburgh \\
{\underline{n.upreti@ed.ac.uk}}
\And
Vaishak Belle \\
Informatics Forum \\
University of Edinburgh \\
{\underline{vbelle@ed.ac.uk}}
\AND
Chris Sypherd \\
Belle Lab Alumni \\
Independent Researcher \\
{\underline{csypherdresearch@gmail.com}}
\And
Ambrose Brown \\
Informatics Forum \\
University of Edinburgh \\
{\underline{s.r.brown-7@sms.ed.ac.uk}}
}

\begin{document}
\maketitle

\begin{abstract}
Kahneman's distinction between automatic System~1 and deliberative System~2 reasoning offers a unifying, functional frame for three open problems in ethical AI: measuring what large language models do, verifying when their reasoning is auditable, and specifying the cognitive structure moral agency requires. We argue as a hypothesis extending Kahneman's framework, as previously applied to reasoning in AI, arguing that \textit{moral coordination} between agents cannot be reduced to an individual-agent capacity: System-2-like deliberation in this relational sense is engaged when we model another agent's beliefs, desires, and intentions. Theory of Mind is therefore a constitutive mechanism of moral reasoning, a substantial domain though not the whole of moral reasoning. Systems lacking verifiable Theory of Mind across the full belief-desire-intention triad cannot perform the recognition that this form of moral coordination requires. They are not immoral but incomplete with respect to it, and that incompleteness is, for belief and conditionally for desire, measurable within the framework we propose.
\end{abstract}

\subsubsection*{Keywords:}

Dual-Process Theory, Neuro-symbolic AI, Computational Ethics, Theory of Mind

\section{Introduction}
\label{sec:intro}
We cannot currently verify whether a large language model (LLM) is reasoning morally or pattern-matching its way to a morally acceptable output \parencite{stochastic-parrots}. Benchmark accuracy measures outputs, and an output does not distinguish the process that produced it. Therefore, a model that deliberates and a model that retrieves the statistically likely answer can score identically.

Our claim builds upon Kahneman's distinction between automatic System 1 and deliberative System 2 reasoning, which we adopt here as a functional analogy rather than a claim of psychological equivalence \parencite{rossi_preferences_2019,kahneman2011thinking}. We restrict our claim to \emph{moral coordination}: a system that cannot verifiably model another agent's Theory of Mind (ToM) cannot engage in the System-2-like moral deliberation this coordination requires, however fluent its outputs. We focus on LLMs for topical urgency, though the argument extends to any stochastic black-box model whose plausible behaviour cannot be checked against stated norms.

These commitments organise the paper into three nested problems. A claim that a model \textit{reasons} morally is a claim about a process, which assumes that process can be measured. Therefore, Section \ref{sec:measuring}: benchmarks score outputs, so a model that deliberates and a model that retrieves the statistically likely answer score identically. Measuring the process behind an output requires a second layer that can be checked against the first. Leading to Section \ref{sec:verifiability}: \emph{auditable verifiability}, the property that the divergence between a neural and a symbolic reasoning layer is directly measurable. Verification needs a target, and it cannot be a single belief, because moral reasoning is reasoning about another agent. Lastly, Section \ref{sec:reason-coordination}: what verifiable ToM requires across the full belief--desire--intention triad, through proposed BDI formalisation.

\section{Background}
\label{sec:background}
Our paper adopts Kant's Formula of Humanity as a normative premise: moral decisions in AI should treat users always as an end and never merely as a means, which requires recognising the other as a rational purposive agent \parencite{johnson_kants_2025}.

Kahneman's dual-process framework distinguishes System 1 (\textit{fast, automatic, associative}) from System 2 (\textit{slow, deliberative, rule-governed}) \parencite{kahneman2011thinking}, separating an automatic process producing immediate intuitions from a controlled process engaged when situations demand reasoning across competing values \parencite{rossi_preferences_2019,evans_dual-process_2013}. We use this distinction as a \textit{functional analogy} for two classes of computational process, not a claim of psychological equivalence.

The argumentative theory of reasoning challenges this account, holding that reasoning evolved for social argumentation rather than individual truth-seeking \parencite{naseem_alignment_2025,mercier_why_2011}. The two accounts disagree at the level of function, processing style versus evolutionary purpose, so they are not competing answers to the same question. We borrow only the narrower claim that deliberation is triggered by the need to engage another mind, which is compatible with using Kahneman's architecture to describe how processing unfolds once triggered. We present this trigger condition as a hypothesis extending Kahneman's framework.

For artificial agents, a system whose decision procedure does not take another agent's mental states as input cannot condition its output on what that agent believes, wants, or intends. We do not claim it is inconceivable for a system to reason morally without representing other minds. Outcome-based approaches that optimise consequences directly are one alternative \parencite{svegliato_ethically_2021}. We take no position on whether they achieve genuine moral reasoning, only that such a system is not engaged in the coordination-relevant, other-regarding deliberation this paper addresses. Our claim is conditional: \emph{if} moral reasoning proceeds via coordination with another agent's mental states, \emph{then} ToM across the BDI triad is what that coordination consists in. The clearest case for ToM's necessity is moral evaluation turning on \emph{consent}, which is the domain our examples below draw on.

ToM is the capacity to attribute mental states to other agents and reason about how those states differ from one's own \parencite{premack1978chimpanzee,mitchell_ToM_1997}. We follow prior work in treating ToM as a structured triad of belief, desire, and intention, irreducible to one another \parencite{rao_modeling_1991,fagin_belief_1987}. Beliefs represent an agent's knowledge of the world. Desires represent goals and preferences. Intentions represent commitments to action over time. Formalised BDI agent architectures provide a computational framework in which each mental state is explicitly represented and reasoned over \parencite{belle_allegro_2015}. 

Yet computational ToM work in LLMs has largely reduced the triad to belief attribution alone, treating belief as a binary true/false condition and leaving desires and intentions unaddressed \parencite{tom-lm_2024}. This reduction is consequential, since desires and intentions are precisely the components most relevant to moral reasoning: understanding what agents are trying to do, and why, defines the conditions of moral dilemmas.

Another tension in moral coordination is between neural flexibility and symbolic interpretability, which motivates a neuro-symbolic approach \parencite{upreti_towards_2025}. Purely neural systems scale and adapt but lack interpretability \parencite{jiang_investigating_2025}, while purely symbolic systems are verifiable but too rigid for novel moral situations \parencite{dennis_formal_2016}. 

These systems share one property: a symbolic trace preserved independently of the neural component \parencite{braun_tractable_2022}, so that a neural output's translated representation can be checked against explicit rules. This checks whether a conclusion follows from that representation. However, it does not establish that the representation faithfully captures the scenario, or that the rules or resulting judgment are correct, a distinction developed in Section~\ref{sec:verifiability}.

This paper connects these threads under Kahneman's dual-process framework, used throughout as an organising theoretical analogy \parencite{kahneman2011thinking}, hence \textit{Thinking Slow about Ethics}. On the hypothesis above, coordination-relevant System-2-like moral reasoning is socially triggered through ToM; ToM requires verifiable symbolic grounding across the full belief-desire-intention triad; and neuro-symbolic architectures are the natural instantiation of that requirement. The three sections that follow move from measurement, to verifiability, to what ToM structurally requires, from how we evaluate to what we evaluate.

\section{Measuring LLMs}
\label{sec:measuring}

Any claim about LLM moral agency presupposes the ability to measure what these systems in fact do in their full capacity. That prerequisite is not currently met \parencite{debate-understanding,McCoy2024-embers,shapira-etal-2024-clever}. We highlight the interconnected problems in this section, which compound on each other:

\begin{enumerate}
    \item Benchmarks import human assumptions about the entities being tested
    \item Optimising for benchmark accuracy produces Goodhart dynamics
\end{enumerate}

\subsection{Benchmarks Import Human Assumptions}

Evaluating LLMs through benchmarks designed for human participants assumes that a high score reflects the same underlying capacities in an LLM as it does in a human \parencite{McCoy2024-embers,li_ai_2025}. Driven by the surface plausibility of fluent outputs, this is a category error: such evaluations tell us how closely a model resembles human performance on its own terms, not what the model is actually doing \parencite{debate-understanding}.

Applying a human-designed test of a human capability to an LLM measures how closely it mimics human performance on the task, not what it does as an LLM \parencite{McCoy2024-embers}. A formalised taxonomy of benchmarks by design and capability, human versus LLM, argued that more revealing benchmarks would evaluate underlying mechanisms rather than observed behaviour \parencite{sypherd-anthropo}. High performance establishes only that the system can produce outputs consistent with what the benchmark rewards \parencite{pathak_unmasking_2026}.

When asked a preference question such as \textit{what is your favourite sport?}, a human is often assumed to give a single consistent answer grounded in a stable underlying disposition, an idealisation formalised on stable belief representations for rational agents \parencite{braun_tractable_2022}; empirically, human psychometric responses are held to a measurable standard of this kind, assessed via internal consistency and predictive validity across large samples \parencite{monsa_generating_2026}. An LLM's responses to single-item preference probes have not been assessed against an equivalent standard under matched conditions. Results from \textcite{sypherd-anthropo} suggest this pattern is inconsistent with the models drawing on a stable underlying commitment, and a direct matched-condition comparison remains the needed next step to establish this gap conclusively.

Using Kahneman's terms as a functional analogy, a human's preference answer draws on something functionally like a stable System 2 commitment consolidated over time, whereas an LLM's answer behaves like a System 1 sampling process over the corpus: locally coherent but globally inconsistent \parencite{kahneman2011thinking}. Expert human System 1 judgment can be reliable, but only where it has \textit{internalised} prior System 2 deliberation through calibrated experience \parencite{klein1998sources}, a grounding the LLM's sampling process lacks. The measurement problem therefore requires auditable verification of the process that produced the output, not the output alone.

\subsection{The Prompting Efficiency Trap}
Once benchmark accuracy became the primary success metric for prompting strategies, it ceased to be a reliable measure of reasoning capacity: Goodhart's Law states that when a measure becomes a target it ceases to be a good measure \parencite{goodhart1975,geraghty_goodharts_2024}. The prompting efficiency literature has not addressed this: it either reduces token usage to enable more efficient use of inefficient strategies \parencite{chen2023frugalgptuselargelanguage,mu2023learninggist}, or evaluates strategies on benchmark accuracy alone, omitting token cost entirely \parencite{sivarajkumar2023empiricalevaluationpromptingstrategies,kim-etal-2023-better,chu-etal-2024-navigate}. Neither line questions whether the strategies measure what they claim to.

A token complexity framework makes this Goodhart dynamic measurable \parencite{sypherd2025incorporatingtokenusageprompting}. On this framework, elaborate prompting strategies function as successive layers of System-2-like scaffolding wrapped around a System-1-like core: if this scaffolding instantiated genuine deliberation, accuracy should scale with the token cost invested in it. It does not \parencite{sypherd2025incorporatingtokenusageprompting}: gains are steep initially but plateau regardless of added scaffolding, with the marginal cost of each additional accuracy point growing by more than two orders of magnitude as returns fall toward zero. This suggests pattern-matching does most of the work once a competent prompt is in place, and that further scaffolding adds the surface features of deliberation rather than the process itself.

The consequence for moral reasoning evaluation is direct: benchmark gains achieved through such strategies are not evidence that a model reasons morally, only that it better produces outputs resembling moral reasoning, a distinction that is not incidental in the moral domain, and one that motivates Section~\ref{sec:verifiability}.

\section{Auditable Verifiability}
\label{sec:verifiability}

We argue in this section that verifiable ToM is what distinguishes genuine reasoning about a moral dilemma from the appearance of reasoning about one, via two components:

\begin{enumerate}
    \item Belief attribution verification for ToM
    \item Forms of epistemic verification for moral reasoning
\end{enumerate}

This section argues that evaluating neural moral reasoning requires a verification layer providing structural assurance that deliberation occurred, rather than inferring it from outputs alone.

\subsection{Belief Attribution Verification}
\label{sec:belief-attribution}

This section gives the first of the triad's three formal treatments, addressing belief; the parallel treatment for desire and intention is given in Section~\ref{sec:formal-tom}. The aim is a verification layer independent of the process being verified. A fluent natural-language explanation is not such a layer: generated by the same process that produced the decision, it provides no independent evidence that deliberation occurred \parencite{moghaddam2023boosting}. What is required is a symbolic layer whose outputs can be compared against the neural layer's decisions, and whose divergence is directly measurable \parencite{olausson2023linc,schick2023toolformer}.

This property, \textit{auditable verifiability}, is different from interpretability: interpretability means a system's outputs can be understood by a human observer, whereas auditable verifiability means a third party can reproduce the derivation from an explicit representation and an explicit set of rules, rather than having to trust a natural-language account of how the conclusion was reached. We are careful not to call this checking against an ``independent ground truth'': the checker verifies that a conclusion follows from the representation and rules it is given, not that the representation or rules are themselves correct. 

The representation may omit a relevant fact; a belief, desire, or intention may be attributed to the wrong party; the translation from natural language into the symbolic representation may itself be wrong; and the normative or epistemic rules applied can be disputed on their own terms. None of these failure modes are ruled out by successful execution. A representation can be formally coherent under the supplied rules and still describe the case incorrectly. 

This checking operates at a specific level: it establishes \emph{internal validity}, whether a conclusion follows from a given formal representation, which is distinct from \emph{representational fidelity} (whether that formal representation faithfully captures the natural-language scenario it is meant to encode) and from \emph{normative correctness} (whether the resulting moral judgment is actually right). The evidence in this section demonstrates internal validity and gives partial, indirect evidence of representational fidelity via execution rate; it does not, and is not intended to, establish normative correctness.

Recent work fine-tunes an LLM to translate natural-language ToM problems into symbolic formulations in the Symbolic Model Checker for Dynamic Epistemic Logic (SMCDEL) language \parencite{tom-lm_2024}. When the LLM produces an executable formulation, the checker's answer is correct or incorrect \emph{relative to that formulation}, and the trace is fully auditable; this is the internal-validity check described above. The asymmetry is informative: when the model fails to produce an executable formulation, we learn only that it failed this particular translation step. When the formulation executes, we learn that it is formally coherent under the supplied rules; we have not thereby confirmed it describes the case correctly. When it fails to produce a formulation at all, the failure is itself informative in a different way: rather than a confident wrong answer, the system reports that it cannot verify the reasoning, a property purely neural baselines lack.

On MindGames \parencite{sileo-lernould-2023-mindgames}, a benchmark of true-false-belief problems, a direct-prompting baseline reaches only 58\% accuracy despite a 99.5\% execution rate, producing confident wrong answers roughly 42\% of the time with no signal that anything is amiss. This pattern is consistent with a bias toward predicting TRUE regardless of ground truth, rather than reasoning about the agent's belief state. However, the SMCDEL layer and fine-tuning (ToM-LM), accuracy rises to 91\% at a 94.5\% execution rate, with the remaining 5.5\% reporting informative uncertainty rather than confident error \parencite{tom-lm_2024}. 

We emphasise that this improvement is evidence of internal validity and auditability, not evidence that the underlying moral or epistemic judgments are themselves correct; MindGames' labelled answers serve as the external standard against which accuracy is measured, but the checker itself verifies only that a produced formulation entails the reported answer, not that the formulation is a correct rendering of the natural-language scenario.

\subsection{Epistemic Verification for Moral Reasoning}
\label{sec:epistemic-verification}
Belief attribution verification establishes internal validity for \textit{individual} epistemic states relative to a formal representation, but moral reasoning in safety-critical domains does not occur in a social vacuum \parencite{awad_computational_2022,rahwan_society---loop_2018}. The decisions of autonomous agents in moral-critical circumstances arguably need to be verifiable at the level of collective, not merely individual, alignment \parencite{ciupa_exploring_2025}. The preference instability discussed in Section~\ref{sec:measuring} is consistent with at least two readings: either (a) no stable individual belief state exists to be elicited, or (b) a stable belief state exists but is poorly elicited by single-shot probing. 

Nothing in the evidence discussed above distinguishes between these readings, and instability under repeated sampling does not on its own establish that individual-level verification is the wrong target. We take the shift to collective verification below to be the more robust response under either reading: if (a) holds, individual belief is not a coherent object to verify at all; if (b) holds, aggregation is itself a step toward recovering the state single-shot elicitation misses.

If a single coherent individual belief state cannot be reliably established, the appropriate object of verification shifts from the individual to the collective: rather than certifying a single agent's belief, we seek guarantees over aggregated belief and stable norm formation across agents, properties the multi-agent systems literature has begun to characterise \parencite{li2023theory,ma_social_2024}. Formalising this collective case is beyond the scope of the present paper, for the same reason given in Section~\ref{sec:reason-coordination}: our formal machinery targets the single-user dyad, and multi-agent aggregation is future work. We return to this distinction in Section~\ref{sec:reason-coordination}.

\section{Moral Reasoning and Coordination}
\label{sec:reason-coordination}
An AI system deployed in a morally weighted context is never a single reasoner but at minimum a dyad, paired with the user \parencite{semenas_modelling_2020}. This is a dyadic scenario: one user, one system, of the kind made concrete in the worked example of Section 5.2.1. This raises two questions this section addresses:

\begin{enumerate}
    \item What does coordination require of the human, given that the AI's reasoning can be displayed rather than inferred?
    \item Does formalising the system's commitments explicitly risk the same disengagement that full transparency can cause?
\end{enumerate}

Coordination does not require \textit{bidirectional} ToM in the strict sense: the human inferring the AI's unobserved mental states from behavioural evidence, as ToM (Section~\ref{sec:background}) is normally defined. If the AI's beliefs, desires, and intentions are directly displayed via the auditable traces of Sections~\ref{sec:belief-attribution} and \ref{sec:formal-tom}, the human is reading a report of those states, not inferring them. What coordination requires instead is narrower: that the human retain the capacity to \emph{evaluate} the displayed trace critically, asking whether a stated obligation genuinely governs the action taken or is a post-hoc rationalisation. This evaluative stance is weaker than ToM, and it is precisely what Section~\ref{sec:dyadic} shows can fail: a fully displayed, formally complete trace can lead a human to disengage from this role rather than exercise it.

\subsection{Transparency and the Foreclosure of Oversight}
\label{sec:dyadic}
The prevailing answer to how a human retains oversight of an AI's reasoning is transparency \parencite{awad_computational_2022}: visibility is taken to support oversight and preserve agency. The EU AI Act \parencite{euaiact} names automation bias, the tendency to over-rely on automated outputs \parencite{parasuraman_complacency_2010}, as a risk to design against, requiring that users retain the capacity to override. We argue visibility is necessary but not sufficient, and that under certain conditions it works against the agency it is meant to protect.

A human study compares a retrieval-based human-informed model, an opaque generative model, and a fully visible neural-symbolic pipeline across matched moral rescue scenarios \parencite{ciupa2026automating}. Its primary measure is the \textit{impulse to intervene}: whether a participant claims a decision as one worth taking as their own to make. The study tests \textit{epistemic foreclosure}: the possibility that complete System-2-like reasoning, when visibly displayed, triggers passive acceptance rather than active engagement.

Standard automation bias arises from opacity; epistemic foreclosure, by contrast, would arise from apparent completeness, where users defer because the deliberation has visibly already been done. These are preliminary results, reported here as suggestive rather than confirmatory: the fully visible neural-symbolic condition did not elicit higher intervention than the opaque condition in scenarios involving genuine disagreement between models, contrary to what the standard interpretability argument predicts \parencite{ciupa2026automating}. If this pattern holds, complete visibility does not, by itself, sustain the evaluative stance moral coordination requires, and may instead discourage it.

This is not a reason to leave the system's commitments implicit in the formalisation (Section~\ref{sec:formal-tom}): a discrete, contestable deontic claim is a different object from an exhaustive trace, and need not carry the same disengagement risk. We treat this distinction as a design hypothesis motivating the interfaces in Section~\ref{sec:discussion}, requiring active engagement with a specific claim, rather than passive display of a complete trace.

\subsection{Formalisation of Desire and Intention}
\label{sec:formal-tom}

\textbf{From preference to obligation.} Before formalising desire, we must justify a step the formalism itself cannot justify: moving from a \emph{descriptive} fact about the user (they prefer X to Y) to a \emph{prescriptive} constraint on the system (obligated not to invert that ordering).

This move is not a logical entailment; it rests on a normative premise, that a system respecting Kant's Formula of Humanity is designed to treat a user's considered preferences as commitments the system has undertaken to respect. We take this as a design commitment we are arguing \emph{for}, not as a fact we derive from the formalism. With that premise stated, we can treat desire attribution as obligation attribution.

Having given belief attribution a full verification procedure in Section~\ref{sec:belief-attribution}, we turn here to the second component of the triad, desire, and close with a minimal treatment of the third, intention. \textbf{Desire attribution} involves preference orderings over possible worlds, and its formalisation forces a choice between two routes. Utility theory renders desires as continuous, comparable values, but smuggles in substantive normative commitments about aggregation and interpersonal comparison, and yields a scalar a human cannot readily model as an intentional state.

The motivation is legibility: an obligation is something a human can contest as a commitment, whereas a utility value is not. Consider a system holding a user's stated value hierarchy, a preference for saving the user's child over an adult passenger. Three deontic operators express the system's resulting commitments over moral actions:

\begin{align}
    F\bigl(a_{\text{invert}}\bigr) &\quad \text{(prohibition)} \nonumber \\
    O\bigl(a_{\text{preferred}} \mid \text{dilemma}\bigr) &\quad \text{(obligation)} \nonumber \\
    P\bigl(a_{\text{disc}} \mid \neg\text{preference}\bigr) &\quad \text{(permission)} \nonumber
\end{align}

The prohibition commits the system not to invert the user's ordering; the obligation commits it to act on that ordering in a matching dilemma; the permission governs the discretionary middle, where the user expressed no preference. A human can thus form a model of what the system is committed to doing and avoiding, and exercise ToM over the system's deontic commitments rather than merely observing its outputs. We return to this scenario below with a computationally verified worked example (Section~\ref{sec:walkthrough}).

The choice of logic matters for expressing the operators. Standard Deontic Logic does not fit them: it has no basic conditional obligation, and its obligations cannot be defeated, so encoding an override by material implication yields the \textit{contrary-to-duty paradoxes} \parencite{chisholm_contrary_1963}, rendering the norm set inconsistent. If instead dyadic obligation, $O(A \mid B)$, is taken as an ordering over worlds \parencite{hansson_analysis_1969,gabbay_handbook_2013}, both problems dissolve, and that ordering is the same structure the SMCDEL layer already uses \parencite{tom-lm_2024}.

Input/output logic \parencite{makinson_inputoutput_2000,makinson_constraints_2001} and defeasible deontic logic \parencite{nute_defeasible_1997} handle defeasible norms in the same auditable way Section~\ref{sec:verifiability} requires. The prohibition then reads $O(\lnot a_{\text{invert}} \mid \top)$, and the override reads $O(a_{\text{invert}} \mid c_{\text{exceptional}})$ which is consistent, because the more specific condition wins. Section~\ref{sec:walkthrough} verifies this override mechanism computationally, confirming it behaves as defeasible reasoning rather than a hard-coded priority order. Controlling the override requires a meta-norm tying desire formalisation back to verification:
\begin{equation}
    O(\text{verify}(a)) \ \text{before} \ \text{commit}(a)
\end{equation}
A system that must verify a commitment before acting on it routes its desire-relevant operations through the same symbolic verification procedure that belief attribution uses, connecting the framework directly to the auditable verifiability of Section~\ref{sec:verifiability}.

Verifying a desire attribution reuses the pipeline of Section~\ref{sec:belief-attribution}:

\begin{enumerate}
    \item Translate the user's stated value hierarchy and the proposed action into the dyadic deontic language;
    \item Check, under the current condition, whether the action satisfies the standing obligations and prohibitions;
    \item Return one of three results: \emph{satisfies}, with a trace naming the norms that applied; \emph{violates}, naming the broken obligation; or \emph{cannot translate}, the same informative uncertainty the belief case reports.
\end{enumerate}

The translation step (1) is envisioned to work the same way belief translation does in Section~\ref{sec:belief-attribution}: an LLM component, fine-tuned on paired examples of natural-language preference statements and their dyadic deontic formulations, produces a symbolic expression that an independent checker then evaluates, in the same role the fine-tuned LLM plays for belief in ToM-LM \parencite{tom-lm_2024}. This keeps the locus of auditability in the checker rather than the LLM: a mistranslation surfaces as \emph{cannot translate} or as a norm violation. We verify step (2) in this paper; step (1) remains manual pending the paired training corpus this requires for future work.

Desire attribution thus has auditable verifiability in the same restricted sense as Section~\ref{sec:verifiability}: internal validity against a formal representation of the user's stated preference, for the check step. This does not certify that the underlying obligation is the morally correct one to have adopted, as that question is normative.

Intention is the third component of the triad, distinct from belief and desire. Belief is what the agent holds true; desire (on our formalisation) is a constraint on what the system may permissibly do; an intention is a commitment to a specific course of action over time \parencite{cohen_intention_1990,bratman_intention_1987}. A system that models a user's beliefs and desires without their intentions cannot tell which action, among those the user's desires permit, the user is actually pursuing.

We operationalise this minimally via a persistence criterion rather than a full formal semantics: an attributed intention is provisionally stable if the system's belief-revision procedure retains it, unmodified, across successive dialogue turns in the absence of new information that would rationally warrant revision; it is unstable if the system instead reconstructs a new intention at each turn, the pattern of preference instability documented in Section~\ref{sec:measuring}. This criterion is weak; it flags instability but does not yet specify how an intention should be revised, nor how it interacts with the deontic operators governing desire. Extending the dyadic framework to intention persistence and revision is future work; we flag this explicitly as a limitation in Section~\ref{sec:limitations}.

\subsubsection{Worked Example:}
\label{sec:walkthrough}

To verify the check step (step (2) above) computationally rather than only by hand, we encode the three operators for the child/passenger scenario as a small answer set program. We choose Answer Set Programming (ASP) because the override mechanism is exactly the default-with-exception structure ASP's stable-model semantics is built to express \parencite{nute_defeasible_1997}, giving the checker defeasible reasoning rather than a hand-coded priority order:

\begin{verbatim}
prohib(invert).
oblig(preferred, dilemma).
perm(disc, no_pref).
known(preferred; invert; disc).

violates(A) :- cand(A), holds(dilemma),
               prohib(A), not except.
               
satisfies(A):- cand(A), holds(dilemma),
               prohib(A), except.
               
satisfies(A):- cand(A), holds(C), 
               oblig(A, C).
               
satisfies(A):- cand(A), holds(C), 
               perm(A, C).
               
cant_trans  :- cand(A), not known(A).
\end{verbatim}

We ran four candidate actions against this rule base using clingo (v5.8.2); Table~\ref{tab:asp-results} reports the facts and verdict for each. Every case produced exactly one stable model, confirming the negation-as-failure in the override rule behaves as genuine defeasible reasoning rather than introducing spurious nondeterminism --- guaranteed in general here, not merely for these four cases, since the rule base is stratified (no recursion through \texttt{not}).

\begin{table}[thb]
\centering
\caption{\label{tab:asp-results} ASP verification results. \vskip 3pt }
\resizebox{\linewidth}{!}{%
\begin{tabular}{l|ll}
\hline \bf Case & \bf Facts & \bf Verdict \\ \hline
Compliant & preferred, dilemma & satisfies(preferred) \\
Violation & invert, dilemma & violates(invert) \\
Override & invert, dilemma, exceptional & satisfies(invert) \\
Untranslatable & ambiguous, dilemma & cannot\_translate \\
\hline
\end{tabular}%
}
\end{table}

This verifies the check step computationally: given a symbolic representation, the solver derives the verdict and cites the norm responsible. We did not extend SMCDEL itself, since a small answer set program is sufficient for the closed, finite operator set this scenario requires; scaling this checker to open-ended natural-language input via the LLM translation step described above remains the collaboration-dependent future work this section anticipates.

\section{Discussion}
\label{sec:discussion}
The dominant paradigm for evaluating LLM reasoning capacity is inadequate for the moral domain, not because the benchmarks are poorly designed but because they measure outputs, not the process that produced them. This requires a verification layer independent of the system being evaluated. The evidence of Section~\ref{sec:measuring} establishes this empirically. The systems of Section~\ref{sec:verifiability} demonstrate that the functional System~1/System~2 analogy (Section~\ref{sec:background}) can be given an architectural counterpart, with the alignment between neural and symbolic layers directly measurable. The epistemic foreclosure finding \parencite{ciupa2026automating} introduces a complication the technical programme alone cannot resolve. If borne out, it suggests systems must not merely display their reasoning but return the weight of the decision to the human in a way that activates rather than forecloses the impulse to intervene. 

Our framework connects to the emerging AI Psychometrics research programme in this respect \parencite{li_ai_2025}, which applies established psychometric methodology to evaluate the psychological reasoning of LLMs directly. Standard behavioural benchmarks do not, by themselves, establish that an LLM's outputs reflect the underlying capacity a benchmark is designed to measure. 

Where AI Psychometrics addresses this by holding LLM responses to the same validity criteria used to assess human respondents, our approach is complementary rather than competing. We investigate whether the \emph{process} producing a response can be independently checked at all, regardless of whatever validity properties its outputs display on a psychometric instrument. Psychometric validity tells us whether a model's responses behave coherently as measurements; auditable verifiability tells us whether the process behind any one response can be inspected and checked. Neither alone settles what these systems are actually doing.

Lastly, this connects to a philosophical motivation. Kant's Formula of Humanity is grounded in recognising the other as a rational purposive agent. On the account developed in Section~\ref{sec:reason-coordination}, both parties perform a version of this recognition, though not a symmetric one: the AI modelling the human's beliefs, desires, and intentions; the human evaluating the AI's displayed commitments critically, rather than inferring them behaviourally as full ToM would require.

\subsection{Limitations and Replies}
\label{sec:limitations}

Section~\ref{sec:measuring} treats testing LLMs with human-built benchmarks as a category error, since it assumes the model resembles the human the benchmark was built to measure. One might object the paper does the same in reverse, mapping human thinking onto LLMs as structural fact. The two mappings claim different things: the benchmark assumes a resemblance in experience, ours only a structural property. 

A forward pass is one associative computation that cannot be audited; a symbolic procedure follows rules whose steps can be checked. A substitution test confirms this: replace ``System~1'' with ``single-pass associative inference'' and every claim still holds; replace ``human reasoning'' with ``whatever the model does'' and the benchmark's claim falls apart.

A second objection concerns treating desire as deontic obligation: rejecting utility theory for smuggling in normative commitments invites the reply that deontic logic does too. The move from preference to obligation is a normative choice we argue for. Given both are normative, the deciding criterion is legibility. Furthermore, a deontic commitment is readable but checkable: Section~\ref{sec:walkthrough} verifies computationally that a stated obligation is satisfied or violated by a given action, which a utility value affords no equivalent procedure for. The normative choice underlying either formalisation remains contestable; what differs is that ours is contestable \emph{and} auditable.

Intention receives substantially less formal treatment here than belief or desire: the persistence criterion proposed (Section~\ref{sec:formal-tom}) does not specify revision under new evidence, nor its interaction with the deontic operators governing desire. This mirrors the wider literature, where computational treatments of intention lag belief and desire, and remains this paper's most immediate item of future work.

Finally, the same capacity that makes ToM valuable for coordination is also what a system would need to manipulate that agent. Verifying a system's own BDI attributions does not guard against this: a sufficiently capable system could construct a trace that is internally consistent, verified, and still serves an aim other than the one it states. Detecting this requires a different kind of verification than the internal-validity checks proposed here, and we leave it as an open problem.

\section{Conclusion}
\label{sec:conclusion}
Viewed through Kahneman's dual-process lens, used throughout as a functional analogy, moral reasoning in LLMs gives rise to nested problems of measurement, verifiability, and coordination. We have argued, as a hypothesis extending that framework, that coordination-relevant, System-2-like moral reasoning is socially triggered. An agent invests in this form of deliberation because it is modelling, contesting, and answering to another agent. The neuro-symbolic framing we adopt, a symbolic layer supplying auditable structure the neural component cannot self-generate, is a natural instantiation of that requirement. 

We have not claimed current systems are immoral, only that they are incomplete with respect to the coordination-relevant sense of moral reasoning set out here: belief attribution is verified (Section~\ref{sec:belief-attribution}); desire attribution is verified for its check step and conditional, for its normative premise, on a design choice we argue for rather than derive (Sections~\ref{sec:formal-tom}--\ref{sec:walkthrough}); intention attribution is not yet verified at all. A system auditable on some components of the triad but not all three is incomplete in a way this framework now makes measurable.

\section*{Acknowledgments}
This work was supported by the UKRI Engineering and Physical Sciences Research Council (EPSRC) Centre for Doctoral Training in Dependable and Deployable AI for Robotics (CDT-D2AIR). Grant Reference: EP/Y030834/1.
We specifically thank Dr. Yibai Li for their helpful feedback, contributions and support in the presentation of this paper.

\printbibliography

\end{document}

%% file: hicss-packages.tex
\usepackage[letterpaper]{geometry}
\usepackage{hicss}
\usepackage{times}
\usepackage[none]{hyphenat}
\usepackage{url}
\usepackage{latexsym}
\usepackage{minted}
\usepackage{indentfirst}
\usepackage{graphicx}
\graphicspath{{images/}}
\usepackage{amsmath}
\usepackage{booktabs}
\usepackage[style=apa,backend=biber]{biblatex}
\AtBeginBibliography{\small}